\documentclass[letterpaper, 10 pt, journal, twoside]{IEEEtran}

\usepackage{amsmath,amsfonts}
\usepackage{algorithmic}
\usepackage{algorithm}
\usepackage{array}
\usepackage[caption=false,font=normalsize,labelfont=sf,textfont=sf]{subfig}
\usepackage{textcomp}
\usepackage{stfloats}
\usepackage{url}
\usepackage{verbatim}
\usepackage{graphicx}
\usepackage{cite}
\usepackage{hyperref}
\usepackage{color}
\usepackage{makecell}
\usepackage{amssymb}
\usepackage{booktabs}
\usepackage{pifont}
\usepackage{placeins}
\usepackage{diagbox}
\usepackage{multirow}
\usepackage{microtype}

\title{
QLIMB: End-to-End Whole-Body Control for Quadruped Loco-Manipulation and Balance on Complex Terrains
}

\author{Quancheng Qian$^{1}$,
Peng Zhai$^{1}$,
Zonghao Zhang$^{1}$,
Long Yang$^{1}$,
Yujie Xiong$^{1}$,
Yuqi Li$^{1}$,\\
Yueqi Zhang$^{1}$,
Kangmai Hu$^{1}$,
Mingyu Liu$^{1}$,
and Lihua Zhang$^{1}$%
\thanks{Manuscript received: February, 26, 2026; Revised May, 25, 2026; Accepted June, 23, 2026.}%
\thanks{This paper was recommended for publication by Editor Jens Kober upon evaluation of the Associate Editor and Reviewers' comments. (Corresponding authors: Peng Zhai, Lihua Zhang)}%
\thanks{$^{1}$Authors are with College of Intelligent Robotics and Advanced Manufacturing, Fudan University, China. (email: {\tt\footnotesize qcqian24@m.fudan.edu.cn, \{pzhai, lihuazhang\}@fudan.edu.cn}).}%
}

\begin{document}

\maketitle

\begin{abstract}
Equipping quadruped robots with manipulators significantly expands their operational workspace. However, for small-scale systems constrained by limited joint torques, achieving robust whole-body control on unstructured terrains remains a substantial challenge. Existing learning-based methods often face an inherent trade-off between locomotion stability and manipulation dexterity: traversing terrains introduces continuous base perturbations that constantly disturb state observations, significantly disrupting precise manipulation learning, whereas training exclusively on flat ground fails to yield robust locomotion skills for unstructured environments. To address these challenges, we propose QLIMB, a novel end-to-end whole-body control framework tailored for small-scale quadruped manipulators. We introduce a latent belief mixing mechanism that adaptively fuses mode-specific state representations to decouple state estimation for agile locomotion and stable manipulation within a unified policy, enabling seamless transitions between mobility and interaction modes. Furthermore, the policy exhibits emergent leg-arm coordination, ensuring smooth postural adaptations and intrinsic self-balancing during manipulation. Extensive real-world experiments demonstrate that QLIMB enables small-scale quadruped manipulators to achieve robust locomotion and stable manipulation on challenging terrains. Project website: \href{https://qlimb-loco.github.io/Qlimb/}{https://qlimb-loco.github.io/Qlimb/}
\end{abstract}


\section{Introduction}

\IEEEPARstart{I}{n} recent years, the motion control of legged robots has advanced. Prior work has demonstrated that legged platforms can achieve robust locomotion in unstructured environments~\cite{RMA, DreamWaQ, HIM}, enabling them to negotiate tasks such as climbing, jumping~\cite{exparkour, parkour, Renet}. Building on these advancements, integrating a robotic arm creates a quadruped manipulator that combines mobility with extended operational workspace. However, this integration introduces high-dimensional actuation and dynamic coupling, posing control challenges. These challenges are particularly pronounced in small-scale systems, where drastic Center-of-Mass shifts during stepping and limited joint torques fail to mitigate manipulator reaction wrenches, severely compromising stability.

\begin{figure}[ht]
\centerline{\includegraphics[width=9cm]{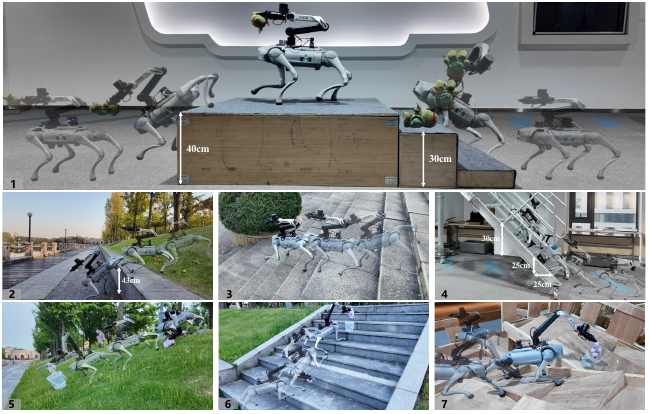}}
\captionsetup{font=scriptsize,skip=1pt}
\caption{Our proposed framework enables the Go2 robot to perform robust agile locomotion while carrying the ARX X5, successfully traversing 25\,cm steep stairs and 43\,cm curbs. Despite the additional payload, QLIMB maintains high stability and executes whole-body manipulation tasks.}
\vspace{-0.6cm}
\label{photo_01}
\end{figure}
\IEEEpubidadjcol

To address coordination and dynamic coupling, Model Predictive Control (MPC) dominates. Frameworks such as RoLoMa~\cite{ferrolho2023roloma}, Unified MPC~\cite{sleiman2021unified}, and recent inverse-dynamics MPC~\cite{molnar2025whole} have demonstrated success by optimizing kinematic, dynamic, and torque-level constraints to handle contact interactions. However, deploying these methods for whole-body loco-manipulation imposes significant computational and modeling challenges. To ensure real-time tractability with increased degrees of freedom, such approaches often resort to simplified dynamic models or decoupled planning strategies~\cite{sleiman2023versatile}, inherently limiting robustness against unmodeled disturbances like ground slippage. Furthermore, standard MPC formulations typically depend on predefined contact schedules or heuristics to manage base-arm interactions, restricting adaptability when executing locomotion or manipulation tasks in unknown or unstructured environments~\cite{ferrolho2023roloma, sleiman2023versatile}.

In contrast, data-driven Reinforcement Learning (RL) has attracted increasing attention due to its inherent robustness to environmental noise and modeling errors~\cite{rudin2022learning}. While recent RL algorithms have enabled whole-body coordinated control in selected scenarios, notable limitations remain. To ease the ``curse of dimensionality'' in training, many approaches decouple base locomotion from arm manipulation~\cite{ma2022combining, zhang2024gamma}, treating the arm as a passive disturbance rather than an active collaborator. Other works~\cite{fu2023deep, wang2024arm}, utilize unified policies but are often limited to 3D end-effector position tracking. Although frameworks like~\cite{liuvisual} extend this to 6D pose tracking, they typically employ hierarchical architectures that delegate arm actuation to Inverse Kinematics (IK) solvers and primarily focus on adapting to object height variations rather than complex terrain traversal. Furthermore,~\cite{pan2025roboduet} relies on a dual-policy coordination framework but is evaluated on simplified terrain. Similarly, while~\cite{lunzuarm} demonstrates capabilities on large-scale wheeled-legged systems, it lacks specific optimizations for traversing complex, rough topography.

Nevertheless, establishing a unified locomotion-manipulation paradigm for small-scale quadruped manipulators remains nontrivial. The central difficulty lies in resolving the inherent tension between mobility and manipulation stability. Because the two objectives induce different reward structures, jointly optimizing them in unstructured environments often leads to a ``training-environment dilemma'': rough terrain necessitates aggressive base stabilization that degrades manipulation precision, while prioritizing manipulation often results in locomotion policies that fail to generalize to complex topography.

To tackle this challenge, we formulate rough-terrain loco-manipulation as a mode-varying whole-body control problem. Assuming compact quadrupeds remain stationary during manipulation, the unified policy needs to remain stable across sequential locomotion-manipulation-locomotion (LML) transitions. We propose \textbf{QLIMB}, a general-purpose whole-body control (WBC) framework for small-scale quadruped manipulators. Unlike prior works that rely on separate controllers or struggle with 6D alignment, QLIMB leverages a unified policy to enable robust traversal and precise interaction. Our main contributions are as follows:

\begin{enumerate}
\item We propose QLIMB, a unified single-stage whole-body control framework for sequential LML tasks on rough terrain. By leveraging a structured alternating command sampling strategy, it balances mode-specific task distributions and achieves agile locomotion alongside stable 6D end-effector control.
\item We introduce a mask-based dual-estimator and a latent belief mixing mechanism to decouple state estimation errors. This uncorrupted perception enables the policy to foster emergent leg-arm coordination, ensuring intrinsic base balance during aggressive arm maneuvers on unstructured surfaces.
\item We validate QLIMB through extensive simulation and real-world experiments, demonstrating the capability to perform agile locomotion and robust whole-body manipulation on complex terrains, significantly expanding the reachable workspace of small-scale robots.
\end{enumerate}

\section{Related Works}

Recent advances in RL have advanced the coordination of legged locomotion and manipulation. Previous frameworks tackled the complexity of whole-body systems by isolating base movement from arm dynamics~\cite{ma2022combining, zhang2024gamma}. In these frameworks, the manipulator is treated as a passive disturbance or controlled separately, limiting potential for whole-body synergy. For instance, Yin et al.~\cite{yin2025unified} utilized adversarial motion priors to enable collision-free planning for a lightweight servo manipulator. However, their framework decouples manipulation via a kinematic planner, limiting the coordination to position-level tracking rather than unified whole-body dynamics. In contrast, unified learning frameworks such as DWC~\cite{fu2023deep} were proposed to jointly optimize locomotion and manipulation. Portela et al.~\cite{portela2024learning} introduced RL for end-effector force control, and Zhi et al.~\cite{zhi2025learning} advanced this by proposing a unified policy capable of hybrid force-position control without external sensors. However, these methods are often limited to 3D end-effector tracking and fail to maintain dynamic stability near structural obstacles like stairs. Although multi-policy architectures such as RoboDuet~\cite{pan2025roboduet} and diffusion-based approaches like UMI~\cite{ha2025umi} improve task versatility and achieve 6D pose control capabilities, they are primarily applied in simple terrains. More recently, MLM~\cite{MLM} explored multi-task whole-body loco-manipulation for quadruped robots with a 6-DoF arm through trajectory-data-driven curriculum learning. However, robust 6D manipulation for compact quadruped manipulators on challenging rough terrains remains insufficiently explored.

Existing research on legged manipulation has largely favored platforms with substantial physical scale to simplify stability control. Portela et al.~\cite{portela2025whole} demonstrate impressive rough-terrain capabilities, but their approach relies on the large-scale ANYmal D platform and requires a separate, pre-trained locomotion policy. Jiang et al.~\cite{lunzuarm} employ a large wheeled-legged platform to achieve high-precision 6D tracking via a nonlinear reward fusion module. However, their method is primarily validated on flat or mild surfaces and lacks the capability to robustly negotiate complex, uneven topography. Large platforms naturally attenuate manipulator-induced coupling through their high mass and inertia. Compact quadrupeds, however, are more vulnerable to self-induced disturbances during aggressive arm motions. Consequently, achieving stable 6D manipulation on unstructured terrain remains challenging for compact legged robots, calling for control strategies that can coordinate terrain-adaptive locomotion with manipulation-oriented whole-body stabilization.

\section{Method}

\subsection{Network Architecture}

\begin{figure*}[htbp]
\vspace{0.12cm}
\centering
\scalebox{1}[0.95]{\includegraphics[width=\textwidth]{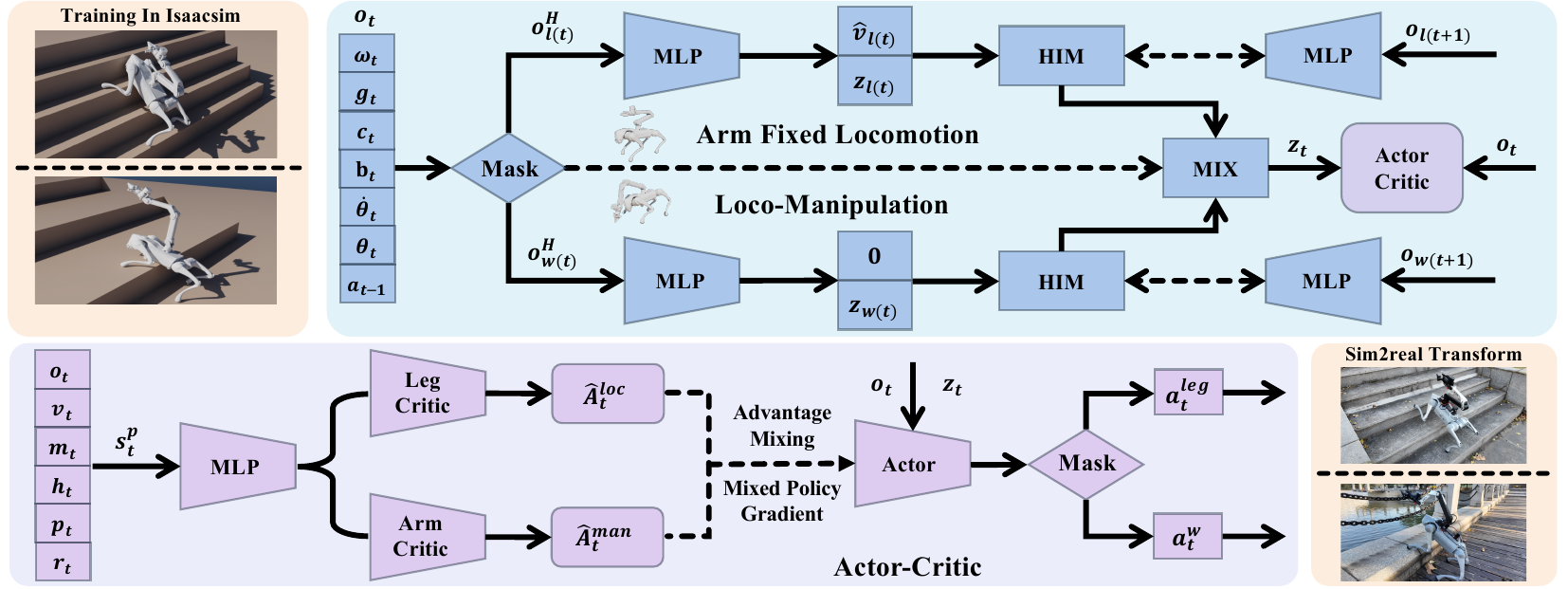}}
\captionsetup{font=scriptsize}
\vspace{-0.6cm}
\caption{Overview of the QLIMB framework. 
\textbf{\textcolor[RGB]{235,130,60}{Top Left:}} Simulation training in Isaac Sim alternating between locomotion and manipulation modes.
\textbf{\textcolor[RGB]{90,155,213}{Top Right:}} Mask-based Dual-Estimator processing proprioception ($o^H_t$) into mode-specific estimates. The MIX module constructs the unified state $z_t$ by concatenating velocity and latents $z_{l(t)}$ or $z_{w(t)}$, where the velocity component is the predicted base velocity $\hat{v}_{l(t)}$ during locomotion and is set to $\mathbf{0}$ otherwise.
\textbf{\textcolor[RGB]{155,120,205}{Bottom Left:}} Leg/Arm critics estimate task-level advantages ($\hat{A}_t^{\text{loc}}, \hat{A}_t^{\text{man}}$); Advantage Mixing forms mixed policy-gradient signals for actor training, and the Actor uses mode-specific heads to output $a_t^{\text{leg}}$ or $a_t^{w}$.
\textbf{\textcolor[RGB]{235,130,60}{Bottom Right:}} Successful Sim-to-Real transfer in diverse physical environments.
}
\vspace{-0.6cm}
\label{pipeline}
\end{figure*}

We present QLIMB, a single-stage, end-to-end RL framework designed to enable robust loco-manipulation. The overall system architecture is illustrated in Fig.~\ref{pipeline}. 

\textbf{State Estimator Design:} 
We employ a dual-branch estimator conditioned on the state mask $\mathcal{M}_t$. The observation history $o^H_t$, with a horizon of $H=6$, is differentiated into $o^H_{l(t)} \in \mathbb{R}^{45 \times 6}$ or $o^H_{w(t)} \in \mathbb{R}^{71 \times 6}$ depending on the mask state. These inputs are subsequently compressed by dedicated MLPs into latent beliefs $z_{l(t)}$ and $z_{w(t)}$, respectively, which are trained using the HIM~\cite{HIM} contrastive prediction loss.

Depending on task mode, the estimator's input and output responsibilities vary. For locomotion mode ($\mathcal{M}_t=0$), the estimator predicts base linear velocity $\hat{v}_{l(t)}$ under ground truth supervision; the latent belief $z_{l(t)}$ generates future state predictions for the HIM module. Conversely, for manipulation mode ($\mathcal{M}_t=1$), velocity estimation is excluded to prioritize modeling whole-body dynamics within $z_{w(t)}$. Consequently, the optimization objective is formulated as:
\begin{equation}
\!\mathcal{L}_{\text{est}} \!=\!
\begin{cases}
\!\mathcal{L}_{\text{MSE}}(\hat{v}_{l(t)}, v_{l(t)}) + \mathcal{L}_{\text{HIM}}(\hat{z}_{l(t)}, z_{l(t)}), \!\!\!\! & \mathcal{M}_t = 0 \\
\!\mathcal{L}_{\text{HIM}}(\hat{z}_{w(t)}, z_{w(t)}), & \mathcal{M}_t = 1
\end{cases}
\end{equation}
where $\mathcal{L}_{\text{MSE}}$ minimizes the reconstruction error between the predicted velocity $\hat{v}_{l(t)}$ and the ground truth $v_{l(t)}$. The two estimators are separate MLP branches selected by $\mathcal{M}_t$. The MIX module forms the actor latent input as $z_t=[\hat{v}_{l(t)},z_{l(t)}]$ for $\mathcal{M}_t=0$ and $z_t=[\mathbf{0},z_{w(t)}]$ for $\mathcal{M}_t=1$, preserving a fixed actor input while suppressing locomotion-oriented velocity errors during manipulation.
\begin{equation}
\mathcal{L}_{\text{HIM}}=-\log
\frac{\exp(\mathrm{sim}(\hat{z}_{t+1}, z_{t+1})/\tau)}
{\sum_{j}\exp(\mathrm{sim}(\hat{z}_{t+1}, z^{j}_{t+1})/\tau)}
\end{equation}
where $\mathrm{sim}(\cdot)$ is cosine similarity and $\tau$ is the temperature, the denominator uses in-batch successor embeddings as negatives.

\textbf{Asymmetric Actor-Critic Network:} 
We adopt an asymmetric actor-critic architecture. The actor input $o_t \in \mathbb{R}^{73}$ contains proprioception, command, previous action, and the mask state. The actor uses a shared trunk with two mode-specific heads: an arm-fixed locomotion head $a_t^{\text{leg}} \in \mathbb{R}^{12}$ for leg target positions, and a loco-manipulation head $a_t^w=[a_t^{\text{leg}},a_t^{\text{arm}}]\in\mathbb{R}^{18}$ for whole-body target positions. The selected output is converted to torques using an implicit PD controller, with the arm held at the locked reference in arm-fixed locomotion.

The critic network accesses privileged information beyond $o_t$, including base velocity $v_t$, masses $m_t$, terrain height map $h_t$, ground-truth EE pose $p_t$, and CoM offset $r_t$. Since locomotion and manipulation exhibit different control characteristics, we use dual critics: the Leg Critic estimates locomotion value/advantage, while the Arm Critic estimates manipulation value/advantage.

\textbf{Advantage Function Computation:}
Let $\hat{A}_t^{\text{loc}}$ and $\hat{A}_t^{\text{man}}$ denote the critic-estimated advantages, not action-wise advantages. Locomotion samples update the locomotion head; manipulation samples split the whole-body head into leg and arm components and form:
\begin{equation}
\begin{aligned}
G_t^{\text{leg}} &=
\log \pi(a_t^{\text{leg}}|o_t)
\left(\hat{A}_t^{\text{loc}}+\beta\hat{A}_t^{\text{man}}\right),\\
G_t^{\text{arm}} &=
\log \pi(a_t^{\text{arm}}|o_t)
\left(\hat{A}_t^{\text{man}}+\beta\hat{A}_t^{\text{loc}}\right).
\end{aligned}
\end{equation}
The per-sample policy-gradient term is selected by mode:
\begin{equation}
\mathcal{J}_{\pi,t}=
\begin{cases}
\log \pi(a_t^{\text{leg}}|o_t)\hat{A}_t^{\text{loc}}, & \mathcal{M}_t=0,\\
G_t^{\text{leg}}+G_t^{\text{arm}}, & \mathcal{M}_t=1,
\end{cases}
\end{equation}
where $\beta=\min(t/T_{\text{mix}},1)$ follows DWC~\cite{fu2023deep}. Locomotion samples use only $\hat{A}_t^{\text{loc}}$, while manipulation samples use DWC-style cross-task mixing; PPO clipping is applied afterward.

\vspace{-0.5em}
\subsection{Environment and Training Strategy}

\textbf{Locomotion and Manipulation Mask:} To enhance terrain traversal and ensure stable manipulation, we partition the policy into locomotion and manipulation components conditioned on the terrain. Specifically, we instantiate 4,096 parallel environments organized into 20 columns. The first 10 are used to train agile locomotion (denoted as set LO), while the remaining 10 are used to train robust locomotion-to-manipulation capability across terrains (denoted as set LM). Experiments show that, compared with using only LM environments, this design improves exploration in the early stage of training and effectively mitigates premature convergence to local optima without modifying the quadruped locomotion reward. In practice, the local optimum typically manifests as the robot terminating the rollout after switching into manipulation mode. In set LO, the arm is locked in a fixed configuration, and arm commands are not sampled. In set LM, locomotion and manipulation commands are sampled alternately, and the observation mask is updated accordingly.

\textbf{Training Environment and Setup:} We tailor the training terrains to specific phase requirements: the LO environments feature discrete obstacles, random roughness, slopes, and stairs, while the LM environments consist of flat ground, stairs, and slopes. Both configurations follow the default curriculum update mechanism. Distinctively, within the QLIMB framework, the LM environments retain mobility in the locomotion state, enabling natural traversal across terrain regions without relying on pre-stored terrain height initialization~\cite{portela2025whole}. To facilitate a complete ``locomotion-to-manipulation-to-locomotion'' behavior loop, we implement a cyclic mechanism where locomotion and manipulation commands are sampled in alternation. This design guarantees that the policy learns to handle both mode transitions and stable execution within a single continuous episode.

\subsection{Refined Training Techniques}
To bridge the sim-to-real gap and improve loco-manipulation coordination, we introduce three strategies: a velocity-conditioned contact reward for stationary stability, a structured command schedule for mode transitions, and randomized arm configurations for robustness. Reward functions, domain randomization settings, and training terrains are detailed on the project website.

\textbf{Foot Contact Reward:} We encourage stable four-foot ground contact whenever the robot is stationary, regardless of the execution mode. We introduce a stationarity condition indicator $C_{\text{stat}}=\mathbb{I}\left(\sqrt{v_x^2+v_y^2}<0.2\right)$, where $v_x$ and $v_y$ are the base linear velocities. When this condition is met (i.e., $C_{\text{stat}}=1$), we apply a binary reward to strictly enforce simultaneous four-foot contact. The final contact reward $R_{\text{contact}}$ is formulated as:
\begin{equation}
  R_{\text{contact}} = - C_{\text{stat}} \cdot \mathbb{I}\left( \sum_{i=1}^{4} \mathbb{I}(F_{i,z} < 1) > 0 \right)
\end{equation}
 \noindent $F_{i,z}$ denotes the vertical contact force of the $i$-th foot, and $\mathbb{I}(\cdot)$ is the indicator function. By conditioning on velocity rather than the task mask, this term provides a stability prior for stationary manipulation by encouraging four-foot support, which enlarges the support polygon and improves robustness to arm-induced CoM shifts. Without this reward, the policy explores non-four-foot contacts on stairs, such as using a lifted leg for support or counterbalance. However, these behaviors reduce the support region, induce body oscillations, and degrade end-effector stability, eventually leading to tripedal support and early termination, consistent with the w/o foot contact ablation in Table~\ref{ablation_study}.

\textbf{Structured Command Schedule:} To foster robust loco-manipulation skills, we employ a fixed interaction cycle of $T=10\,\mathrm{s}$ structured to ensure safe mode transitions. During manipulation phase ($t=0{\sim}5\,\mathrm{s}$), the interface operates in task space; the arm 6D pose command is linearly interpolated to the new target over a transition window ($t=0{\sim}1\,\mathrm{s}$) and held constant thereafter ($t=1{\sim}5\,\mathrm{s}$) to stabilize the end-effector. Conversely, in the locomotion phase ($t=5{\sim}10\,\mathrm{s}$), the quadruped immediately resumes locomotion under the unified closed-loop policy at $t=5\,\mathrm{s}$, while the arm control interface switches to joint space. Specifically, during the first second of this phase ($t=5{\sim}6\,\mathrm{s}$), the arm joints are linearly interpolated to the default locked configuration in parallel with the resumed locomotion, preventing abnormal behaviors or singularities that could arise from task-space control if the target locked configuration lies outside the reachable workspace. Arm retraction is only a reference; locomotion remains closed-loop. Once the arm reaches the locked configuration, locomotion continues with a consistent payload distribution ($t=6{\sim}10\,\mathrm{s}$).

\textbf{Randomized Arm Locked Configuration:} To improve locomotion capability under varying payload conditions, we randomize the default locked arm configuration by applying perturbations to the arm joint positions in a subset of the LO environments at each reset. This augmentation strengthens the locomotion policy by exposing it to different payload distributions induced by diverse arm configurations.

\section{Experiments}

\subsection{Experimental Setup and Deployment Details} \label{Exp section 1}

The experimental platform is a Unitree Go2 quadruped equipped with an anteriorly mounted ARX X5 arm, providing an extended forward workspace and a total system mass of 19\,kg. The policy is trained in IsaacLab on an NVIDIA RTX 4090 GPU for 15,000 iterations, taking approximately 5 hours, yielding a robust policy suitable for sim-to-real transfer.
For deployment, the policy runs on the robot's onboard NVIDIA Orin NX computer via the Unitree SDK and ARX X5 API. The overall control loop operates at 50\,Hz. The policy outputs actions for the 18 degrees of freedom, which are converted into target positions via a PD controller. In contrast, gripper commands are directly mapped from the operator's remote controller inputs via the arm API.

\subsection{Experiments in Simulation} \label{Exp section 2}

To evaluate the contribution of each QLIMB component, we conduct the following comparison studies:
\begin{itemize}
    \item w/o dual est: uses a single estimator with a 73D observation input.
    \item w/o HIM: removes the HIM module.
    \item w/o foot contact: removes the foot contact reward.
    \item w/o adv: removes the proposed advantage computation/mixing strategy.
    \item w/o mask: uses a 71D observation input and does not use the mask to distinguish modes.
    \item all loco-manipulation: trains the loco-manipulation task in all environments simultaneously.
    \item HIM / DWQ / RMA + IK: employs HIM, DWQ, or RMA as the locomotion policy combined with an Inverse Kinematics (IK) solver for manipulation tasks.
    \item HIM / DWQ / RMA WBC: replaces QLIMB's dual-estimator with HIM, DWQ, or RMA while using the same LO/LM split, terrain curriculum, reward setting, command schedule, and training budget.
\end{itemize}

\textbf{Design of the locomotion-manipulation switching experiment:} We evaluate 500 parallel environments on a ``locomotion–manipulation–locomotion'' task across terrains of increasing difficulty (stair height 5--20\,cm, slope $25^{\circ}$--$35^{\circ}$). Each episode starts with 5\,s of locomotion at 0.8\,m/s, followed by a manipulation phase consisting of a 1\,s reach and a 1\,s hold, after which locomotion resumes as the arm retracts. We define unitless curriculum levels from 1 to 10 with linearly increasing difficulty. If the robot succeeds, the difficulty increases by one level; otherwise, it resets and continues at the same level. We report the mean achieved curriculum level across all environments after 5 minutes of testing. For environments below level 8, we track the most recent failure state (L: locomotion, M: manipulation). If failures in a specific state exceed 80\% of the total failures, we append M or L to the recorded difficulty to indicate the dominant bottleneck.

\vspace{-0.1cm}
\setlength{\tabcolsep}{1.6pt}
\renewcommand{\arraystretch}{1.4}
\begin{table}[htbp]
\centering
\vspace{0.12cm}
\caption{QLIMB Comparison Study.}

\setlength{\tabcolsep}{2.2pt}
\renewcommand{\arraystretch}{1.3}
\footnotesize

\begin{tabular}{
    >{\centering\arraybackslash}m{2.2cm}
    >{\centering\arraybackslash}m{1.18cm}
    >{\centering\arraybackslash}m{1.58cm}
    >{\centering\arraybackslash}m{1.18cm}
    >{\centering\arraybackslash}m{1.58cm}
}
\toprule
\textbf{Methods} & \textbf{Up Stairs} & \textbf{Down Stairs} & \textbf{Up Slope} & \textbf{Down Slope} \\
\midrule
QLIMB           & 9.84    & 9.48    & 9.79    & 9.57 \\
w/o dual est    & 7.76(M) & 9.12    & 8.23    & 8.89 \\
w/o HIM         & 6.28(L) & 8.26    & 6.67(L) & 8.08 \\
w/o foot cnt    & 6.38(M) & 5.64(M) & 6.37(M) & 5.25(M) \\
w/o adv         & 8.64    & 8.23    & 8.43    & 7.86(M) \\
w/o mask        & 4.65(L) & 6.38(M) & 5.47(L) & 6.16(M) \\
all loco-mani   & \textemdash & \textemdash & \textemdash & \textemdash \\
\midrule
HIM + IK        & 8.24(L) & 6.68(M) & 8.45(L) & 6.43(M) \\
DWQ + IK        & 7.78(L) & 6.45(M) & 7.83(L) & 6.65(M) \\
RMA + IK        & 6.85(L) & 5.24(M) & 6.32(L) & 6.08(M) \\
\midrule
HIM WBC         & 6.47(L) & 7.63(M) & 7.22(L) & 7.19(M) \\
DWQ WBC         & 6.22(L) & 7.46(M) & 6.65(L) & 6.87(M) \\
RMA WBC         & 5.38(L) & 6.24(M) & 5.80(L) & 6.43(M) \\
\bottomrule
\end{tabular}
\label{ablation_study}
\vspace{-0.82cm}
\end{table}

As illustrated in Table~\ref{ablation_study}, the Two-Est structure enhances mobility in tasks such as stair climbing and slope traversal by designing separate estimator modules based on mask states. The HIM module estimates the robot's response to external disturbances, significantly increasing the navigable terrain difficulty and improving the robustness of manipulation tasks under challenging conditions. The foot contact reward proves critical for maintaining stability on rugged terrain and successfully completing manipulation tasks; as terrain difficulty increases, the success rate of the control group without this reward drops significantly due to the inability to remain stationary. The w/o adv variant degrades performance, especially on difficult terrains, indicating that advantage mixing strengthens arm-base coordination. In scenarios without mask codes, although the robot learns to perform simultaneous loco-manipulation, it struggles with difficult terrain and exhibits significant EE jitter during manipulation, yielding sub-optimal results. Finally, without modifying the original quadruped locomotion reward function, the ``all loco-manipulation'' control group tends to terminate the current trajectory prematurely during training upon switching back to locomotion mode, failing to complete normal training. 

Finally, we conduct experiments combining locomotion algorithms, DWQ~\cite{DreamWaQ}, HIM~\cite{HIM}, and RMA~\cite{RMA}, with an Inverse Kinematics (IK) solver. Policies are trained by treating the manipulator as a payload and incorporating a foot contact reward. These architectures struggle when adapted for coupled loco-manipulation. Limited traversability restricts ascending tasks, while arm dynamics cause instability and tipping during descents. The WBC variants trained under the loco-manipulation distribution improve manipulation stability in several descending cases, but their mixed estimators entangle locomotion-oriented state estimation with manipulation dynamics. This limits their locomotion capability on ascending terrains and highlights the benefit of our dual-estimator design. These results underscore the necessity of QLIMB's whole-body control to manage base-arm coupling and ensure robustness across diverse terrains.

\begin{figure*}[htbp]
\vspace{0.15cm}
\centering
\includegraphics[width=\textwidth]{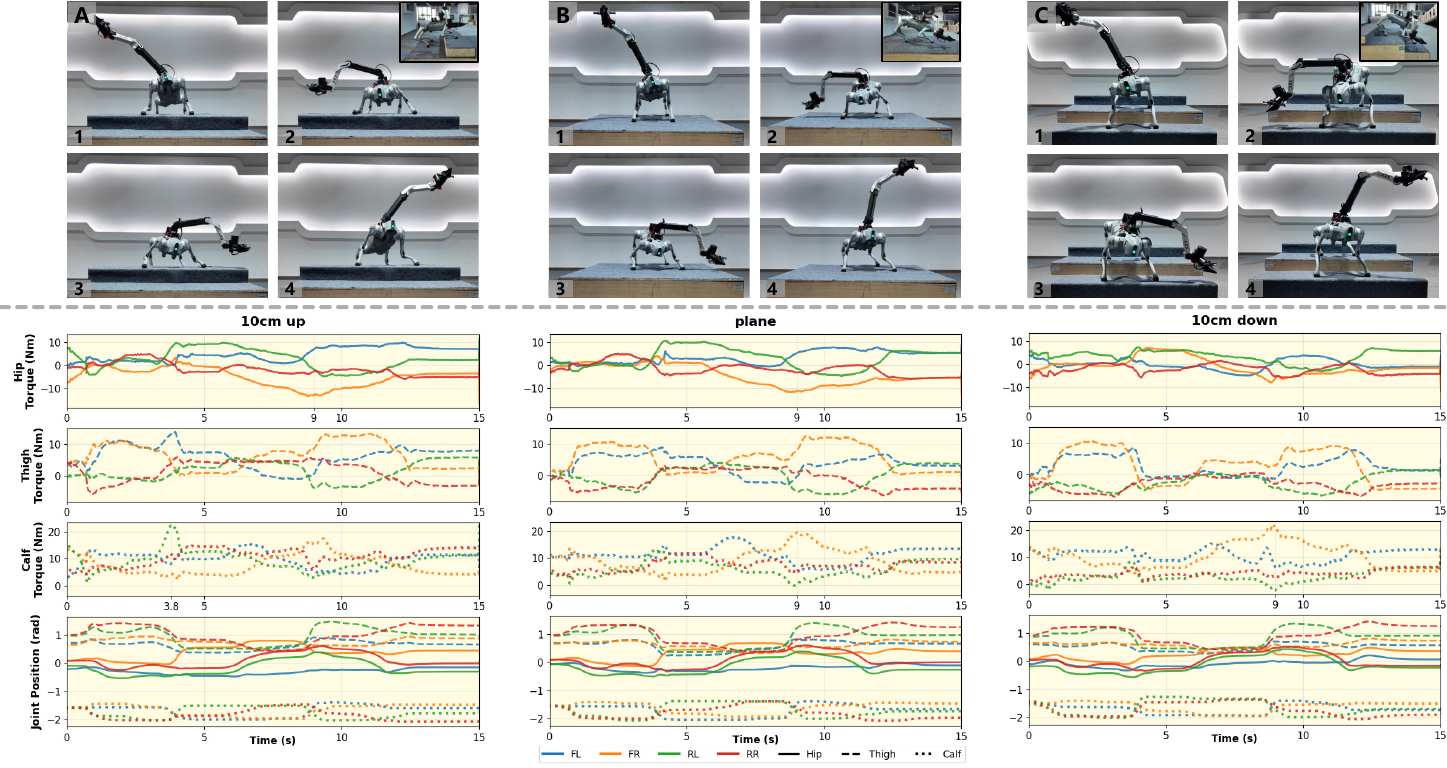}
\captionsetup{font=scriptsize}
\vspace{-0.6cm}
\caption{Experimental results of whole-body manipulation on (A) 10\,cm Up-step, (B) Flat ground, and (C) 10\,cm Down-step. 
\textbf{Top:} Snapshots of the dynamic motion. 
\textbf{Middle \& Bottom:} Joint torque and position profiles. 
The results highlight three key behaviors: 
(1) \textbf{Hip Stability:} Torque peaks in Row 1 reflect lateral inertial forces, which are notably suppressed in the pitch-down posture (Scenario C); 
(2) \textbf{Torso Synchronization:} The correlation between Thigh torques (Row 2) and positions (Row 4) indicates active postural modulation; 
(3) \textbf{Load Transfer:} Calf torques (Row 3) show adaptive load shifting between rear and front legs in response to arm-induced CoM variations.}
\label{photo_wave}
\vspace{-0.70cm}
\end{figure*}

\textbf{Quantitative Evaluation on Complex Terrains:} In Table~\ref{comparison-tests}, we provide a quantitative comparison between QLIMB and open-source WBC frameworks (RoboDuet and DWC). Since the baseline methods cannot locomote on rough terrains, we initialize the robots on each challenging surface and issue three randomized manipulator command samples for each terrain-method pair to evaluate balance maintenance and 6D end-effector tracking. While all methods exhibit reliable stability on flat terrain, the limitations of the baselines become evident as terrain difficulty scales. Both RoboDuet and DWC suffer severe performance degradation due to their lack of adaptability on complex terrains, completely failing to maintain balance on extreme terrains such as $\pm 18$\,cm stairs and $\pm 30^{\circ}$ slopes. In contrast, QLIMB demonstrates remarkable robustness, successfully navigating the entire tested spectrum and maintaining a minimum of $83.2\%$ survival rate even in the most challenging boundary cases.

\begin{table}[t]
\centering
\vspace{0.12cm}
\caption{Comparison of Accuracy and Survival Rate across Different Terrains. \textbf{Robo.}: RoboDuet; \textbf{Pos.}: Position Error; \textbf{Ori.}: Orientation Error, measured by quaternion geodesic distance and scaled by $10^{-2}$; \textbf{Surv.}: Survival Rate. Note: ``\textemdash'' indicates the robot failed to maintain balance.}
\label{comparison-tests}
\renewcommand{\arraystretch}{1.0}

\resizebox{\linewidth}{!}{
\begin{tabular}{cc ccc cc ccc}
\toprule
\multirow{2}{*}{\textbf{Terrain}} & \multirow{2}{*}{\textbf{Diff.}} & \multicolumn{3}{c}{\textbf{Pos. Error (cm) $\downarrow$}} & \multicolumn{2}{c}{\textbf{Ori. Error (-) $\downarrow$}} & \multicolumn{3}{c}{\textbf{Surv. Rate (\%) $\uparrow$}} \\

\cmidrule(lr){3-5} \cmidrule(lr){6-7} \cmidrule(lr){8-10}

 &  & \textbf{Ours} & Robo. & DWC & \textbf{Ours} & Robo. & \textbf{Ours} & Robo. & DWC \\ \midrule

\multirow{6}{*}{\shortstack{Stairs\\(cm)}} 
 & -18 & \textbf{19.9} & 20.9 & \textemdash & \textbf{72.3} & \textemdash & \textbf{85.8} & 0.0 & 0.0 \\
 & -12 & \textbf{15.2} & 19.2 & \textemdash & \textbf{66.6} & \textemdash & \textbf{91.6} & 0.0 & 12.6 \\
 & -6  & \textbf{12.2} & 16.3 & 34.3 & \textbf{54.4} & 60.4 & \textbf{94.2} & 76.4 & 66.8 \\
 & 6   & \textbf{11.3} & 13.8 & 21.3 & \textbf{48.8} & 58.8 & \textbf{96.4} & 80.2 & 67.6 \\
 & 12  & \textbf{12.7} & 15.7 & 26.3 & \textbf{50.6} & 62.6 & \textbf{84.0} & 77.2 & 47.8 \\ 
 & 18  & \textbf{15.5} & \textemdash & \textemdash & \textbf{63.4} & \textemdash & \textbf{83.2} & 0.0 & 0.0 \\ \midrule

\multirow{6}{*}{\shortstack{Slope\\(deg)}} 
 & -30 & \textbf{21.4} & \textemdash & \textemdash & \textbf{76.4} & \textemdash & \textbf{84.6} & 0.0 & 0.0 \\
 & -20 & \textbf{16.3} & 17.4 & \textemdash & \textbf{67.9} & \textemdash & \textbf{87.4} & 23.2 & 34.8 \\
 & -10 & \textbf{13.4} & 14.8 & 27.3 & \textbf{59.6} & 64.4 & \textbf{96.2} & 78.4 & 78.6 \\
 & 10  & \textbf{11.7} & 13.5 & 24.3 & \textbf{52.3} & 54.4 & \textbf{96.8} & 81.2 & 81.0 \\
 & 20  & \textbf{13.9} & 16.5 & 31.5 & \textbf{55.5} & 58.5 & \textbf{92.4} & 48.6 & 55.2 \\
 & 30  & \textbf{14.5} & \textemdash & \textemdash & \textbf{64.7} & \textemdash & \textbf{88.2} & 0.0 & 0.0 \\ \midrule

Plane & 0 & \textbf{11.0} & 11.5 & 20.5 & \textbf{47.7} & 49.5 & \textbf{99.6} & 99.2 & 98.4 \\ \bottomrule
\end{tabular}
}
\vspace{-0.72cm}
\end{table}

Beyond merely avoiding failure, QLIMB effectively bounds the 6D tracking errors during the manipulation phase. For instance, on a $-10^{\circ}$ slope, DWC and RoboDuet suffer from position errors of $27.3$ and $14.8$, respectively, whereas QLIMB tightly restricts the error to $13.4$. Furthermore, the data reveals a consistent performance asymmetry between ascending and descending tasks of identical absolute difficulty. For example, descending a $-18$\,cm step yields noticeably higher tracking errors ($19.9$ pos., $72.3$ ori.) compared to ascending an $18$\,cm step ($15.5$ pos., $63.4$ ori.). This discrepancy is fundamentally rooted in the system's physical configuration: the manipulator's mounting position is relatively close to the front, shifting the nominal center of mass (CoM) forward. Descending tasks inherently exacerbate this forward weight transfer, thereby significantly increasing the underactuated dynamics' instability and the overall control difficulty.

\subsection{Quantitative Analysis of Dynamics and Representations} \label{Exp section 3}

\subsubsection{Experiment I: Dynamic Coupling and Terrain Interaction}
We evaluate the controller's robustness under rigorous dynamic coupling by executing a continuous composite manipulator trajectory involving rapid pitch-yaw coordination and manipulator extension across varying terrains. Fig.~\ref{photo_wave} visualizes the torque responses and joint kinematics.

\textbf{Row 1: Hip Joint (Adduction/Abduction Stability).}
The Hip joints govern stability through adduction and abduction. For the Front-Right (FR) leg, the torque exhibits a peak at $t \approx 9\,\mathrm{s}$ during the \textbf{10\,cm Up} and \textbf{Plane} scenarios. This timing corresponds to the manipulator executing an accelerating transverse sweep from right to left (Yaw: $-0.5\pi \to 0.5\pi$), which generates inertial forces. However, in the \textbf{10\,cm Down} scenario, this peak is suppressed ($\approx -7$\,Nm vs. $\approx -13$\,Nm). This reduction stems from the pitch-down posture, which optimizes the gravitational vector and reaction moment arm relative to the hip axis, affording an alignment for resisting the arm-induced roll moment.

\textbf{Row 2 \& 4: Thigh Joint (Torque-Position Synchronization).}
The Thigh torque (Row 2) exhibits a sinusoidal pattern that closely tracks the low-frequency oscillations observed in the Thigh Joint Positions (Row 4). This correlation confirms that the controller actively modulates the thigh stiffness to follow the torso's ``breathing'' motion, ensuring continuous postural adjustment in synchronization with the arm's motion phases, rather than treating the arm as a static disturbance.

\begin{figure*}[htbp]
\vspace{0.15cm}
\centering
\includegraphics[width=\textwidth]{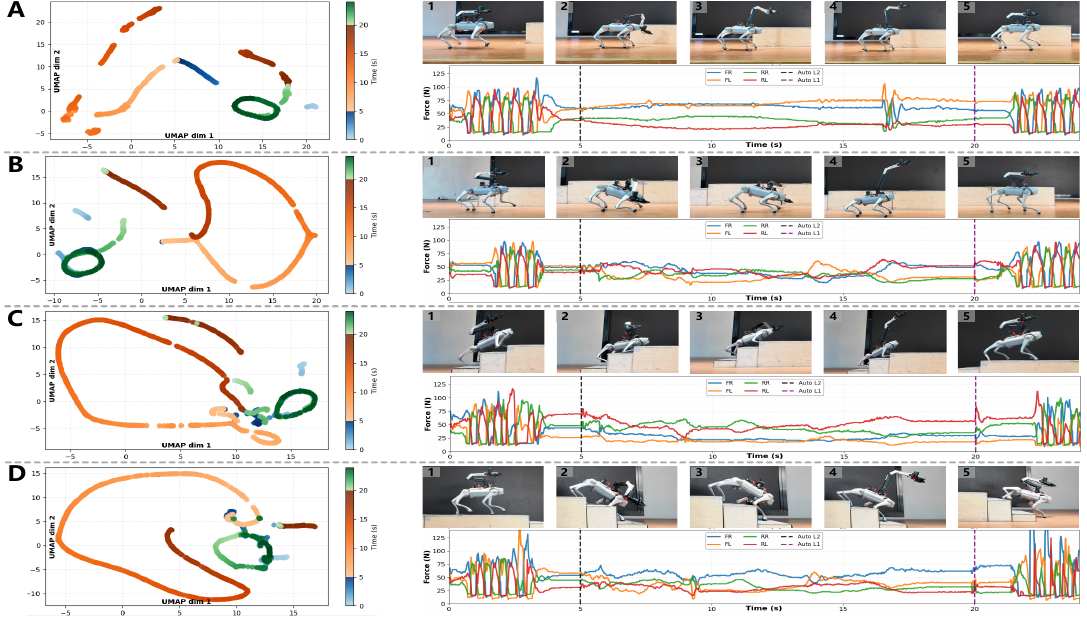}
\captionsetup{font=scriptsize}
\vspace{-0.6cm}
\caption{Validation of continuous Locomotion-Manipulation-Locomotion transitions. 
We compare (A) the IK Baseline with (B) our framework on flat ground, and further evaluate our method on varying terrains: (C) 20\,cm Up-stairs and (D) 20\,cm Down-stairs.
\textbf{Left:} UMAP projections.
\textbf{Right:} Ground reaction forces and motion snapshots.}
\label{loco-mani-loco-test}
\vspace{-0.75cm}
\end{figure*}

\textbf{Row 3: Calf Joint (Gravity Compensation).}
The calf joints are sensitive to gravitational loading and CoM shifts. During Posterior Loading (10\,cm Up), the pitch-up posture shifts the CoM rearward, causing the Rear-Left (RL) calf torque to peak at $t \approx 3.8\,\mathrm{s}$. The manipulator maintains a high-pitch, right-biased configuration (Pitch $\approx 0.4\pi$, Yaw $\approx -0.5\pi$), which maximizes the load transfer and places stress on the RL leg. For Anterior Loading (Plane \& 10\,cm Down), where the CoM shifts forward, the FR calf torque dominates, peaking at $t \approx 9\,\mathrm{s}$. This coincides with the manipulator's low-pitch sweeping phase where the arm is extended and depressed (Pitch $\approx-0.4\pi$). Such a configuration creates the longest forward lever arm, necessitating high torque output from the front legs to counter the gravitational moment.

\subsubsection{Experiment II: Mode Switching and Representation Analysis}
Building on the stability demonstrated in stationary manipulation, the second phase evaluates the system's capability in handling hybrid dynamics during continuous locomotion-manipulation transitions.

\textbf{Comparison with IK Baseline:} 
We compare the IK baseline (utilizing the QLIMB-Loco module for the quadruped and the IK solver for arm control; Fig.~\ref{loco-mani-loco-test} A) against the proposed framework (Fig.~\ref{loco-mani-loco-test} B). In the \textbf{UMAP projections}, the baseline (Fig.~\ref{loco-mani-loco-test} A, left) exhibits a discontinuous topology, in contrast to the structured manifold in Fig.~\ref{loco-mani-loco-test} B. Regarding the \textbf{force profiles}, the baseline (Fig.~\ref{loco-mani-loco-test} A, right) suffers from a ``front-heavy'' bias inherent to this arm placement. In contrast, driven by unified whole-body coordination, our framework regulates the system dynamics to achieve a balanced inter-limb loading distribution. This coordination effectively mitigates the front-heavy bias, quantified by a lower force variation across all four feet ($28.54\,\mathrm{N}$ vs. $78.68\,\mathrm{N}$ for baseline) during manipulation ($t \in [5, 20]\,\mathrm{s}$).

\textbf{Force Adaptation and Smoothness:}
The force profiles (Fig.~\ref{loco-mani-loco-test}, B-D, right) demonstrate transitions between locomotion and manipulation.
\begin{figure}[t]
\vspace{0.1cm}
\centering
\includegraphics[width=\linewidth]{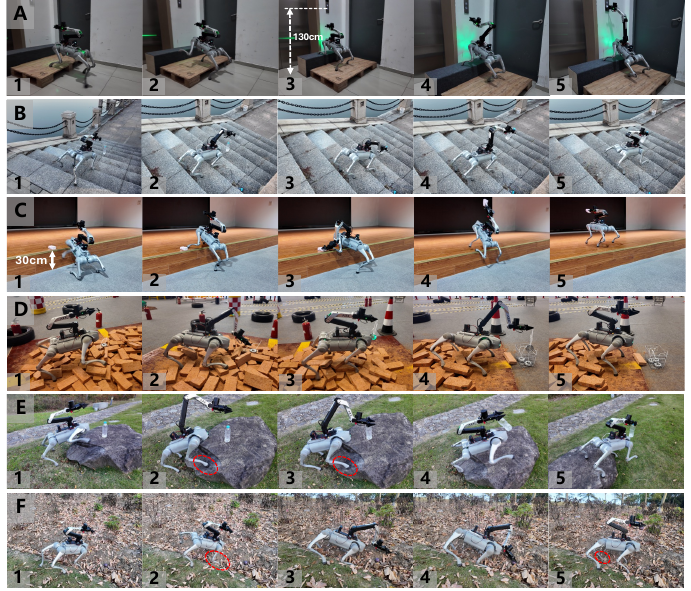}
\captionsetup{font=scriptsize}
\vspace{-0.6cm}
\caption{Real-world demonstration of QLIMB performing diverse loco-manipulation tasks across complex environments.}
\label{lianxutu}
\vspace{-0.7cm}
\end{figure}
Although terrain effects are observed—such as transient oscillations in the \textbf{Up-Stairs} scenario and elevated walking forces in the \textbf{Down-Stairs} scenario due to gravitational projection—the smoothness validates the framework's robustness. The system mitigates impacts without requiring manual gain scheduling.

\textbf{Latent Space Topology:}
The UMAP projections (Fig.~\ref{loco-mani-loco-test}, B-D, left) reveal a ``Cycle-Arc-Cycle'' topology, providing evidence of generalization. Locomotion phases form cycles, while the manipulation phase ($5\,\mathrm{s} < t < 20\,\mathrm{s}$) manifests as open arcs, capturing the periodicity of the body state under stabilization. \begin{figure}[htbp]
\vspace{0.1cm}
\centerline{\includegraphics[width=8.8cm]{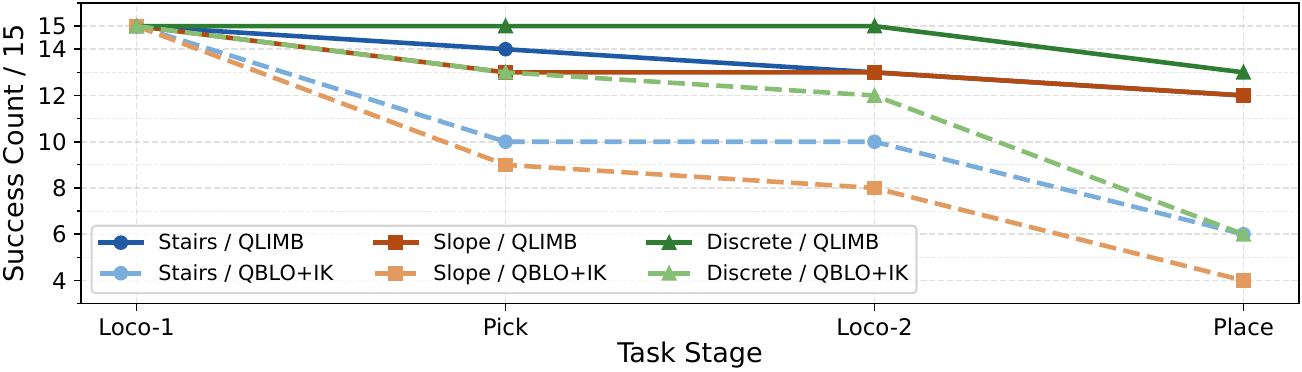}}
\captionsetup{font=scriptsize}
 \vspace{-0.1cm}
\caption{Stage-wise success counts in real-world loco-manipulation trials.}
\vspace{-0.7cm}
\label{real_world_stage_counts}
\end{figure}In the \textbf{Down-Stairs} scenario, the arc exhibits discontinuities consistent with foot slippage induced by the forward-shifted CoM, preventing the formation of a cycle.

\subsection{Versatile Task Execution via Unified Whole-Body Control} \label{Exp section 4}

QLIMB preserves the workspace of WBC systems while maintaining balance across complex environments.  As shown in Fig.~\ref{photo_01}, the system traverses severe obstacles, including 43\,cm curbs and continuous stairs with a 25\,cm rise and 25\,cm run, and performs grasping while negotiating 30\,cm steps. Fig.~\ref{lianxutu} provides real-world demonstrations across scenarios. The robot performs operations, including pressing an elevator button at a height of 130\,cm (A), retrieving objects on stairs (B), and grasping lateral targets (C). QLIMB also completes pick-and-place tasks on fragmented bricks (D), irregular rocks (E), and unstructured ditches (F), even under occasional foot slippage indicated by red circles. These demonstrations show that the policy regulates posture under terrain-induced disturbances and handles diverse target positions in unstructured environments.

\begin{figure}[htbp]
\vspace{0.15cm}
\centerline{\includegraphics[width=8.55cm]{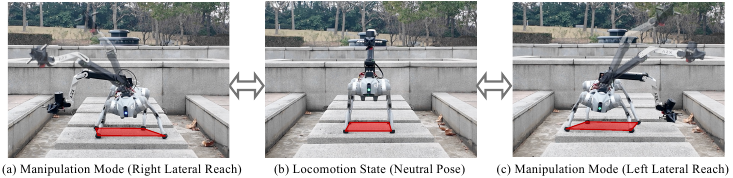}}
\captionsetup{font=scriptsize}
\caption{Demonstration of adaptive stance reconfiguration. 
In contrast to the neutral locomotion pose (b), the robot spontaneously adopts a crouching posture during manipulation (a), (c).}
\vspace{-0.5cm}
\label{triangle}
\end{figure}

To further quantify real-world performance, we evaluate a four-stage loco-manipulation sequence consisting of locomotion, object picking, locomotion, and object placing. Each task is repeated 15 times on stairs, slopes, and discrete terrains, with success recorded at each stage. Each point in Fig.~\ref{real_world_stage_counts} reports the number of successful completions among 15 trials, and the curves visualize how failures accumulate through the task sequence. 
QLIMB maintains consistently higher completion counts than the QBLO+IK baseline across terrains, whereas the baseline curves drop more sharply after the Pick and Place stages.
This trend suggests that real-world failures mainly arise from manipulation-related challenges, including arm-induced whole-body disturbances and the limited reachable workspace of the mounted arm, rather than initial terrain traversal.

Beyond these task-level results, the learned policy exhibits intrinsic whole-body coordination by optimizing the support polygon. Mechanically, the stability of a legged system is governed by the projection of its CoM within the support polygon defined by the contact feet; a larger area provides a greater margin against tipping. As illustrated in Fig.~\ref{triangle}, our method actively modulates the base pose to maximize this stability margin. Specifically, the policy spontaneously adopts a crouching and distinctly asymmetric stance during manipulation. Unlike hard-coded heuristics, this learned strategy naturally lowers the CoM and directionally expands the support polygon opposite to the arm's bias, stabilizing the system against arm-induced disturbances.

\section{Conclusions}
In this letter, we propose QLIMB, an end-to-end framework unifying agile locomotion and robust manipulation for quadruped robots. By leveraging a mask-based dual-estimator and a structured alternating command sampling strategy, we decouple state estimation errors and balance task distributions, effectively resolving the conflict between mobility and stability. Real-world validation confirms that QLIMB ensures agile mobility and robust 6D end-effector control across unstructured environments, outperforming existing methods in terrain adaptability. However, manipulation precision is compromised on highly challenging terrains, where the policy prioritizes base stability over aggressive arm maneuvers. The current system is limited to small, lightweight objects due to the gripper aperture and arm payload, and it does not explicitly model object collision avoidance or stable object transport during locomotion. Future work will integrate vision-based object localization, object-aware stabilization, and advanced control strategies to achieve autonomous mobile manipulation.








\bibliographystyle{IEEEtran}
\bibliography{mylib}
\end{document}